\documentclass[runningheads]{llncs}
\usepackage[T1]{fontenc}
\usepackage{newtxtext}       %
\usepackage[varvw]{newtxmath}       

\usepackage{enumitem}
\usepackage[ruled,vlined]{algorithm2e}
\usepackage{algpseudocode}
\usepackage{tcolorbox}
\usepackage[table]{xcolor}
\usepackage{minted}
\usepackage{cleveref}
\usepackage{booktabs}
\usepackage{multirow}
\usepackage{graphicx}
\usepackage{subcaption}

\newcommand{\boxheading}[1]{%
    \par\medskip\noindent
    \hrulefill\hspace{0.6em}\textbf{\textsc{#1}}\hspace{0.6em}\hrulefill
    \par\smallskip
}

\begin{document}
\title{X-PEC: eXplainable \& eXecutable Pairwise Embedding Comparison}
%

\author{Mohammad Reza Ghasemi Madani\inst{1}\thanks{Corresponding authors}\and
        Rina Carines Cabral\inst{1} \and
        Joonho Paik\inst{2} \and\\
        Kyungreem Han\inst{2} \and
        Jey Han Lau\inst{1} \and
        Soyeon Caren Han\inst{1}$^*$}

\authorrunning{MRG Madani et al.}
\institute{University of Melbourne \and Korea Institute of Science and Technology
}

\maketitle              
\begin{abstract} 
Assessing whether two representation spaces are structurally 
consistent is critical for multilingual retrieval, clustering, 
and data auditing. Conventional measures such as cosine similarity, 
CCA, and CKA summarize pairwise correspondence or global dependence 
but do not test whether two spaces preserve local neighborhood 
topology, allowing localized or distributed misalignment to hide 
behind strong aggregate scores. We introduce \textbf{X-PEC} 
(\textbf{eXplainable and eXecutable Pairwise Embedding Comparison}), a 
graph-spectral framework that unifies mismatch detection, localization, 
and alignment. X-PEC constructs $q$-nearest neighbor graphs over paired 
instances and compares their normalized Laplacians, aggregating multiple 
spectral directions via a Ky-Fan discrepancy to capture structural 
disagreement dispersed across semantic regions. Further, the leading 
eigendirections of the Laplacian difference yield spectral attribution 
scores that localize corrupted instances and improve detection under 
distributed mismatch
. Finally, we show that under matched training budgets, augmenting 
standard alignment objectives with X-PEC reduces cross-lingual 
discrepancy and improves neighborhood-level retrieval.
\end{abstract}

\keywords{Cross-Lingual Representation Alignment 
          \and Graph Spectral Analysis
          }

\section{Introduction}

Representation spaces are a central interface in modern data-mining 
systems. They support retrieval, clustering, 
and multilingual information access by mapping heterogeneous observations 
into a shared vector space. In multilingual settings, this shared-space 
assumption is particularly consequential: representations of 
semantically equivalent examples 
should not only be close as individual pairs, but 
also induce compatible local neighborhoods
. When this geometric consistency fails, cross-lingual retrieval can 
become unreliable, clusters can mix incompatible semantic regions, 
and errors may remain hidden behind 
strong aggregate alignment scores. Despite its importance, 
assessing whether two embedding spaces are \emph{structurally consistent} 
remains difficult. Common comparison measures, including cosine similarity, 
canonical correlation analysis (CCA), centered kernel alignment (CKA), 
and rank-based correlations
, provide useful summaries of pairwise correspondence or global dependence. 
However, these measures do not directly test whether two spaces preserve 
the same local neighborhood topology. This distinction matters in realistic 
data-mining pipelines. A representation may retain high global correlation 
after a subset of examples has been displaced, paired representations 
have been permuted, or local semantic neighborhoods have been rewired. 
Such local and distributed failures are precisely the cases that matter 
for auditing data quality, diagnosing model behavior, and improving 
cross-lingual representations.

We formulate this problem as \emph{pairwise embedding comparison}: given 
two embedding spaces over the same set of instances, how can we detect, 
localize, and correct structural disagreement between them? A useful 
solution should satisfy three requirements. First, it should be sensitive 
to local neighborhood changes while remaining robust to benign 
transformations
. Second, it should identify \emph{where} disagreement arises, rather 
than returning only a single global score. Third, it should be executable: 
its diagnostic signal should be usable for improving representation geometry
.

We introduce \textbf{X-PEC} (\textbf{eXplainable and eXecutable Pairwise 
Embedding Comparison}), a graph-spectral framework for auditing and 
aligning embedding spaces. X-PEC converts each embedding space into 
a $k$-nearest neighbor graph and compares their normalized graph Laplacians. 
The resulting Laplacian difference captures disagreement in local connectivity
. To capture mismatch spread across multiple semantic regions, X-PEC aggregates 
multiple spectral directions through a Ky-Fan discrepancy rather than 
relying on a single dominant eigenvalue.
This formulation provides both explanation and intervention. The leading 
eigendirections of the Laplacian difference assign contribution scores 
to instances, enabling X-PEC to rank examples and local regions responsible for 
mismatch. The same discrepancy can be incorporated into a differentiable 
alignment objective, encouraging two representation spaces to preserve 
compatible neighborhood structures 
. X-PEC therefore provides a unified \emph{detect--localize--align} 
workflow 
. We establish that X-PEC is invariant to node permutations and stable 
under bounded perturbations 
. We further show that its multi-eigendirection formulation is suited 
to distributed mismatch: when an identical corruption budget is dispersed 
over several disconnected regions, a single-eigenvector score can miss 
substantial structural change, whereas the Ky-Fan discrepancy accumulates 
evidence across affected regions. We evaluate X-PEC on multilingual 
representations from Multi30k and XNLI, covering language pairs with 
different scripts 
and degrees of cross-lingual divergence. Across embedding- and graph-level 
corruptions, X-PEC is sensitive to changes that preserve global statistics 
but disrupt local neighborhood topology. Its attribution scores identify 
corrupted instances, and its multi-eigendirection objective improves 
detection under distributed mismatch. Finally, under matched training budgets, 
augmenting standard alignment objectives with X-PEC reduces cross-lingual 
structural discrepancy and improves neighborhood-level retrieval
. Our contributions are as follows:

\begin{itemize}
\item We formulate pairwise embedding comparison as a structural
representation-auditing problem and identify local neighborhood topology
as a missing component of existing 
comparison metrics.

\item We propose X-PEC, a graph-spectral framework that compares
representation spaces through Laplacian differences and aggregates
distributed mismatch through a 
Ky-Fan discrepancy.

\item We make embedding comparison explainable and executable: X-PEC
localizes mismatch-contributing instances through spectral attributions and
uses the same signal as an alignment regularizer.

\item We provide theoretical guarantees for perturbation stability,
permutation invariance, and sensitivity to distributed mismatch.

\item Across multilingual Multi30k and XNLI settings, we demonstrate
corruption detection, instance-level 
localization, and improved
cross-lingual 
alignment under matched training conditions.

\end{itemize}

\section{Related Work}

\paragraph{\textbf{Representation and Graph Structural Comparison.}}
Representation-similarity methods compare learned embeddings across models,
layers, or training runs using CCA \cite{hotelling1936relations}, SVCCA \cite{raghu2017svcca}, PWCCA \cite{morcos2018insights}, CKA \cite{kornblith2019similarity}, representational similarity
analysis (RSA) \cite{kriegeskorte2008representational}, kernel eigendecomposition \cite{jalali2025towards}, or usable information \cite{almudevar2026bridging}.  
These approaches summarize linear correspondence, kernel similarity, or pairwise relations between representation spaces, but do not directly assess whether they retain the same local neighborhood topology. 
Graph-comparison methods characterize relational structure using graph kernels, diffusion-based similarity, graph edit distance approximation, or spectral signatures
\cite{vishwanathan2010graph,koutra2013deltacon,verma2025grail,huang2026towards,tsitsulin2018netlsd}. While
spectral methods capture global connectivity and cluster structure, they
typically compare independent graphs with a graph-level score. In contrast,
X-PEC compares neighborhood graphs constructed over the \emph{same paired
instances}. Laplacian discrepancy detects local structural disagreement,
while leading spectral directions localize instances responsible for
that mismatch. Unlike post-hoc graph-comparison metrics, the same
discrepancy can be optimized as an alignment regularizer.

\paragraph{\textbf{Cross-Lingual Representation Alignment.}} Cross-lingual representation learning maps semantically corresponding texts
from different languages into a shared embedding space through bilingual
mapping \cite{xing2015normalized,lample2018word,feng2025word}, parallel-data supervision \cite{feng2025word,yamamoto2026cross}, translation ranking \cite{wang2021aligning,feng2022language}, or multilingual
pretraining \cite{conneau2020unsupervised,feng2022language,zhang2026one}. These methods primarily optimize agreement between matched examples or language-level distributions. However, high translation-pair similarity does not guarantee that local semantic neighborhoods are preserved across languages, nor does it reveal which examples cause an observed misalignment.
X-PEC is complementary to existing alignment objectives. Rather than replacing them, it audits whether an alignment method preserves dataset-level neighborhood geometry and uses the resulting structural discrepancy to improve that geometry. This yields a unified framework for detecting, localizing, and correcting cross-lingual representation mismatch.

\section{X-PEC}
\label{sec:xpec}

\subsection{Methodology}

\paragraph{Problem setup.}
Let $\{(x_i^{(1)},x_i^{(2)})\}_{i=1}^{n}$ denote paired instances from two
representation spaces. In our multilingual setting, $x_i^{(1)}$ and
$x_i^{(2)}$ are semantically equivalent examples expressed in two languages.
An encoder produces embeddings
$Z^{(1)}, Z^{(2)} \in \mathbb{R}^{n \times d}$, where the $i$th row in both
matrices corresponds to the same underlying instance. Our goal is to determine
whether the two spaces preserve compatible local neighborhood structure, to
identify the instances responsible for structural disagreement, and to use this
signal to improve alignment.

\paragraph{Neighborhood graphs.}
We first $\ell_2$-normalize all embeddings. For each space
$a \in \{1,2\}$, we construct a weighted $q$-nearest-neighbor graph
$G^{(a)}=(V,A^{(a)})$, where $V$ contains the same $n$ paired instances in
both spaces. Let $\mathcal{N}^{(a)}_q(i)$ denote the $q$ nearest neighbors of
instance $i$ in $Z^{(a)}$. We define the symmetric affinity matrix
\begin{equation}
A^{(a)}_{ij} =
\begin{cases}
\exp\left(-\|z_i^{(a)}-z_j^{(a)}\|_2^2/\tau\right),
& j \in \mathcal{N}^{(a)}_q(i) \text{ or } i \in \mathcal{N}^{(a)}_q(j),\\
0, & \text{otherwise},
\end{cases}
\label{eq:affinity}
\end{equation}
where $\tau$ is a temperature parameter and $A^{(a)}_{ii}=0$. Let
$D^{(a)}$ be the corresponding degree matrix, with
$D^{(a)}_{ii}=\sum_j A^{(a)}_{ij}$. We then compute the normalized graph
Laplacian
\begin{equation}
L^{(a)} = I - (D^{(a)})^{-1/2} A^{(a)} (D^{(a)})^{-1/2}.
\label{eq:laplacian}
\end{equation}

\paragraph{Spectral structural discrepancy.}
X-PEC compares the two neighborhood structures through their Laplacian
difference:
\begin{equation}
\Delta L = L^{(1)}-L^{(2)}.
\label{eq:laplacian_difference}
\end{equation}
Although $L^{(1)}$ and $L^{(2)}$ are positive semidefinite,
$\Delta L$ is generally indefinite. We therefore measure discrepancy with the
Ky-Fan $m$-norm,
\begin{equation}
\Phi_m(\Delta L)
= \|\Delta L\|_{(m)}
= \sum_{r=1}^{m}\sigma_r(\Delta L),
\label{eq:xpec_discrepancy}
\end{equation}
where $\sigma_1(\Delta L)\geq\cdots\geq\sigma_m(\Delta L)$ are the $m$
largest singular values. Since $\Delta L$ is symmetric, this is equivalently
the sum of the $m$ largest absolute eigenvalues. Aggregating multiple spectral
directions allows X-PEC to capture mismatch distributed across several
semantic regions, rather than only the largest single deviation.

\paragraph{Instance-level localization.}
Let $(\lambda_r,v_r)$ denote the eigenpairs associated with the $m$ largest
absolute eigenvalues of $\Delta L$. We assign each instance $i$ the spectral
contribution score
\begin{equation}
s_i = \sum_{r=1}^{m} |\lambda_r|v_{r,i}^{2}.
\label{eq:xpec_attribution}
\end{equation}
The score aggregates the contribution of instance $i$ across the dominant
mismatch directions. Instances with high $s_i$ are therefore those whose local
neighborhoods contribute most strongly to the discrepancy between the two
embedding spaces. We use these scores to rank and inspect cross-lingual
alignment failures.

\paragraph{Executable alignment.}
X-PEC can be incorporated into an existing alignment objective. Let
$\mathcal{L}_{\mathrm{base}}(\theta)$ denote a base training loss, such as a
cosine-based or CKA-based alignment objective, with encoder parameters
$\theta$. We optimize
\begin{equation}
\min_{\theta}\;
\mathcal{L}_{\mathrm{base}}(\theta)
+ \beta \Phi_m\left(\Delta L_\theta\right),
\label{eq:xpec_loss}
\end{equation}
where $\beta$ controls the strength of structural regularization.

The hard $q$-NN selection in Eq.~\ref{eq:affinity} is not differentiable.
Therefore, when optimizing Eq.~\ref{eq:xpec_loss}, we use a differentiable
soft relaxation:
\begin{equation}
\bar{A}_{ij}^{(a)}
=
\begin{cases}
\exp\left(-\|z_i^{(a)}-z_j^{(a)}\|_2^2/\tau\right), & i\neq j,\\
0, & i=j.
\end{cases}
\label{eq:soft_affinity}
\end{equation}
We construct $\bar{L}^{(a)}$ and $\Delta\bar{L}$ using
Eqs.~\ref{eq:laplacian}--\ref{eq:laplacian_difference}, replacing
$A^{(a)}$ with $\bar{A}^{(a)}$. This permits gradients to flow through the
graph construction during training. Hard $q$-NN graphs are used for evaluation
and instance-level localization, where explicitly measuring local neighborhood
preservation is the objective.

\subsection{Theoretical Properties}
\label{sec:theory}

We next establish properties of X-PEC relevant to representation auditing. All
proofs are provided in the supplementary material.

\begin{theorem}[Stability under perturbations]
\label{thm:stability}
Let $L^{(1)},L^{(2)}\in\mathbb{R}^{n\times n}$ be normalized graph
Laplacians, and let $\Delta L=L^{(1)}-L^{(2)}$. Suppose perturbed Laplacians
$\widetilde{L}^{(1)},\widetilde{L}^{(2)}$ satisfy
\begin{equation}
\left\|L^{(a)}-\widetilde{L}^{(a)}\right\|_2\leq\epsilon,
\qquad a\in\{1,2\}.
\end{equation}
Then, for
$\widetilde{\Delta L}=\widetilde{L}^{(1)}-\widetilde{L}^{(2)}$,
\begin{equation}
\left|
\Phi_m(\Delta L)-\Phi_m(\widetilde{\Delta L})
\right|
\leq 2m\epsilon.
\end{equation}
\end{theorem}

Theorem~\ref{thm:stability} shows that small perturbations to either embedding
graph cannot cause an arbitrarily large change in the X-PEC discrepancy.

\begin{theorem}[Permutation invariance]
\label{thm:permutation}
Let $P$ be a permutation matrix applied identically to the nodes of both
graphs. Then the permuted Laplacian difference is
$\Delta L'=P\Delta L P^\top$, and
\begin{equation}
\Phi_m(\Delta L')=\Phi_m(\Delta L).
\end{equation}
\end{theorem}

Thus, X-PEC depends on neighborhood structure rather than the arbitrary order
in which paired instances are stored.

\begin{proposition}[Sensitivity to distributed mismatch]
\label{prop:distributed}
Suppose $\Delta L$ is block diagonal over $c$ disjoint affected regions,
with each block contributing leading singular value $\sigma^{(j)}_1$.
For $m\geq c$,
\begin{equation}
\Phi_m(\Delta L)
\geq
\sum_{j=1}^{c}\sigma^{(j)}_1,
\end{equation}
whereas a single-direction measure captures only
\begin{equation}
\|\Delta L\|_2
=
\max_{1\leq j\leq c}\sigma^{(j)}_1.
\end{equation}
In particular, when the affected regions have comparable magnitude,
$\Phi_m(\Delta L)$ grows approximately linearly with the number of affected
regions, while $\|\Delta L\|_2$ does not.
\end{proposition}

This property motivates the multi-eigendirection formulation: structural
mismatch may be dispersed across several semantic clusters rather than
concentrated in one dominant region.

\begin{lemma}[Connection to local neighborhood structure]
\label{lem:neighborhood}
For $i\neq j$, the normalized Laplacian entry is
\begin{equation}
L^{(a)}_{ij}
=
-\frac{A^{(a)}_{ij}}
{\sqrt{D^{(a)}_{ii}D^{(a)}_{jj}}}.
\end{equation}
Therefore, $\Delta L_{ij}$ directly measures disagreement in the normalized
connectivity between instances $i$ and $j$ across the two representation
spaces.
\end{lemma}

\section{Experiments}

To evaluate cross-lingual representation comparison and alignment, we structure our 
experiments around four research questions. To validate generalization across varying 
degrees of linguistic divergence, we select language pairs from XNLI~\cite{conneau2018xnli} 
and Multi30k~\cite{elliott-EtAl}
, as detailed in \cref{tab:language-pairs}.
We also evaluate Qwen~\cite{qwen3technicalreport}, Gemma~\cite{gemmateam2026gemma4}, 
and Llama~\cite{grattafiori2024llama3herdmodels} 
to examine how model families affect each metric.
To obtain sentence representations, each input sequence is passed through the encoder, 
and attention-masked mean pooling is applied over the final hidden layer
.

\subsection*{RQ1: Can X-PEC Detect Local Structural Mismatch?}
To evaluate whether X-PEC detects local structural mismatches, we compare X-PEC's sensitivity to
two categories of perturbations: (1) Embedding-based corruptions that modify individual representations 
and include \textbf{Gaussian noise injection}, which corrupts a subset of embeddings with additive 
Gaussian noise; \textbf{norm-bounded shift}, which displaces embeddings in random 
directions with a fixed $\ell_2$ norm; and \textbf{feature masking}, which randomly 
zeros out dimensions in selected embeddings; (2) Graph-based corruptions, which leave embedding vectors intact
while altering neighborhood structure, including 
\textbf{within-cluster permutation}, which shuffles node assignments within each cluster; 
\textbf{translation-pair swapping}, which swaps a node with a semantically similar 
neighbor; and \textbf{local-neighborhood rewiring}, which randomly rewires edges to 
nodes within 2 hops.
%
%
Across corruption types and severities, we test each metric for a monotonic response to 
structural degradation and evaluate clean-versus-corrupted detection via AUROC.

\begin{table}[t]
\centering
\caption{Cross-lingual evaluation pairs and their properties.}
\label{tab:language-pairs}
\resizebox{0.7\textwidth}{!}{%
\begin{tabular}{@{}lcll@{}}
\toprule
\multicolumn{1}{c}{\textbf{Dataset}} & \multicolumn{1}{c}{\textbf{Pair}}      & \multicolumn{1}{c}{\textbf{Properties}}          \\ \midrule
Multi30k                             & (en-de/fr)                             & High-resource European pair with shared script.  \\
Multi30k                             & (de-fr)                                & High-resource, non-English pair.                 \\
XNLI                                 & (hi-ur)                                & Near-identical grammar with different script.    \\
XNLI                                 & (zh/ar-en)                             & High-resource unrelated pair.                    \\
XNLI                                 & (zh-hi)                                & Unrelated families, distinct non-Latin scripts   \\ \bottomrule
\end{tabular}%
}
\end{table}

\subsection*{RQ2: Does Multi-Directional Aggregation Detect Distributed Mismatch?}
We analyze X-PEC's sensitivity to localized and distributed corruption and test the 
necessity of the multi-directional Ky-Fan objective ($\Phi_m(\Delta L)$). Holding 
the total corruption budget ($B$) fixed, we contrast two perturbation regimes: 
(i) a localized regime, where mismatches are concentrated within a single cluster, and 
(ii) a distributed regime, where the same budget is spread across multiple disjoint clusters. 

\subsection*{RQ3: Can X-PEC Localize Mismatched Instances?}
X-PEC enables interpretable diagnostics by localizing where cross-lingual alignment fails. 
%
Under controlled corruption, 
we rank all instances by their spectral attribution scores derived from the leading 
eigenvectors of $\Delta L$. We then evaluate whether the highest-contributing nodes 
correspond to the true perturbed instances, and present both quantitative and qualitative 
analyses of these failure cases.

\subsection*{RQ4: Does X-PEC Improve Structural Alignment?}
We investigate whether alignment improves underlying representation geometry rather 
than merely optimizing the spectral training objective. Specifically, we compare three 
configurations: (1) the unaligned base encoder, (2) a model trained with a standard 
alignment objective, and (3) the same objective augmented with X-PEC regularization. 
All models are trained and evaluated under matched data, compute, and parameter budgets 
across seen and held-out language pairs
. 

\begin{figure}[t]
    \centering
    \includegraphics[width=\linewidth]{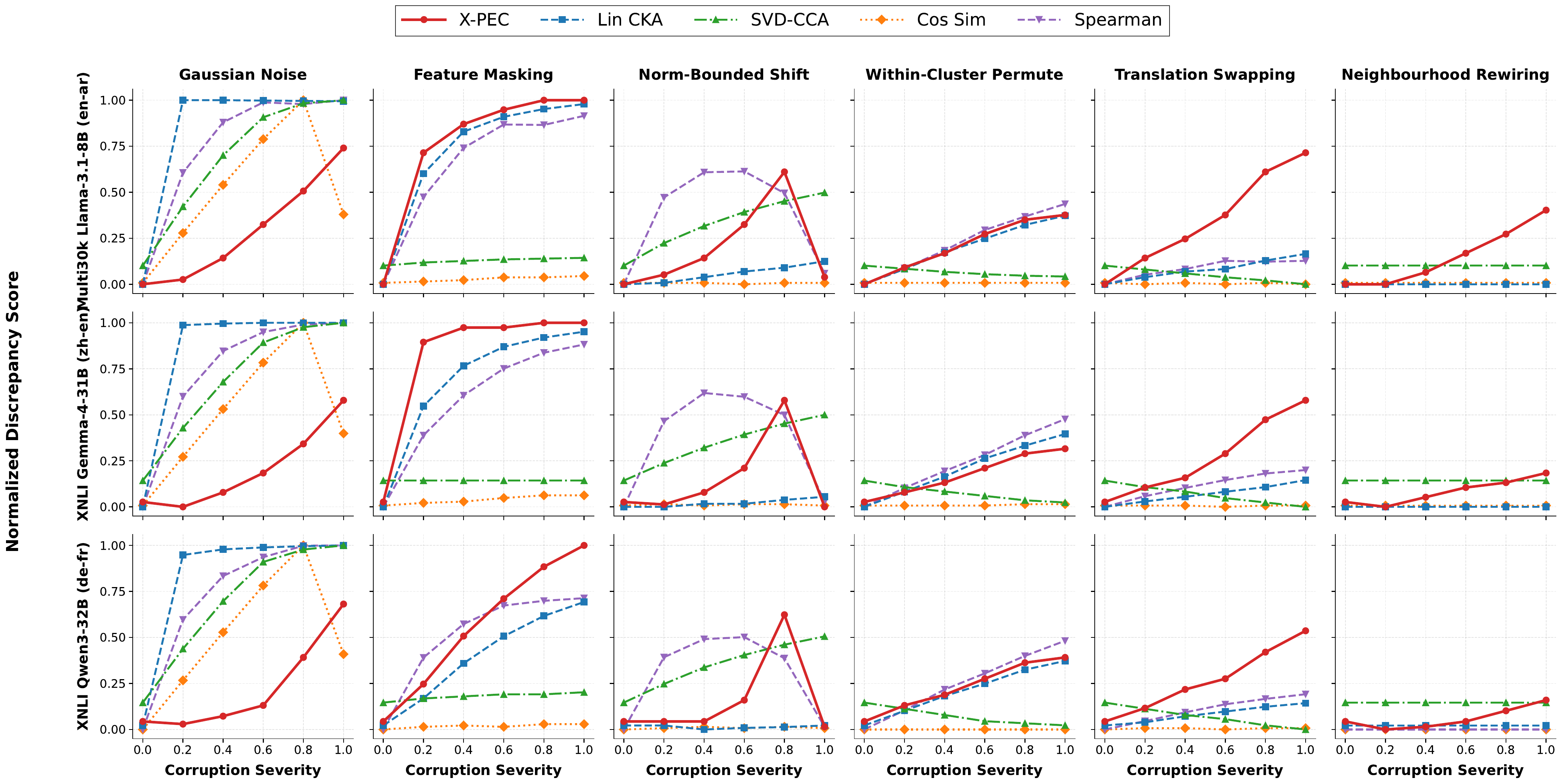}
    \caption{Normalized discrepancy under different corruption settings and severity.}
    \label{fig:corruption_vs_severity}
\end{figure}


\section{Results}

To address RQ1, \Cref{fig:corruption_vs_severity} shows how X-PEC and baseline metrics respond to increasing corruption severity. To compare methods on a common scale, we apply global min-max normalization to each metric across all six corruption types within each model--dataset setting. Across all three settings, X-PEC is the only metric that reliably scales with severity across both embedding- and graph-based corruptions, achieving near-perfect monotonicity on 5 of the 6 regimes. In contrast, conventional metrics exhibit three failure modes: (1) topological blindness under \textit{Local-Neighborhood Rewiring}, where all baselines remain flat; (2) sign inversion or insensitivity under \textit{Within-Cluster Permutation} and \textit{Translation-Pair Swapping}, where CCA inverts, and cosine similarity remains flat; and (3) early saturation under \textit{Gaussian Noise} (CKA saturates at severity 0.2) and subspace invariance under \textit{Feature Masking} (CCA).
Overall, larger models show greater initial resilience to mild perturbations, while X-PEC consistently tracks manifold degradation without saturating or inverting.

\begin{figure}[t]
    \centering
    \includegraphics[width=\linewidth]{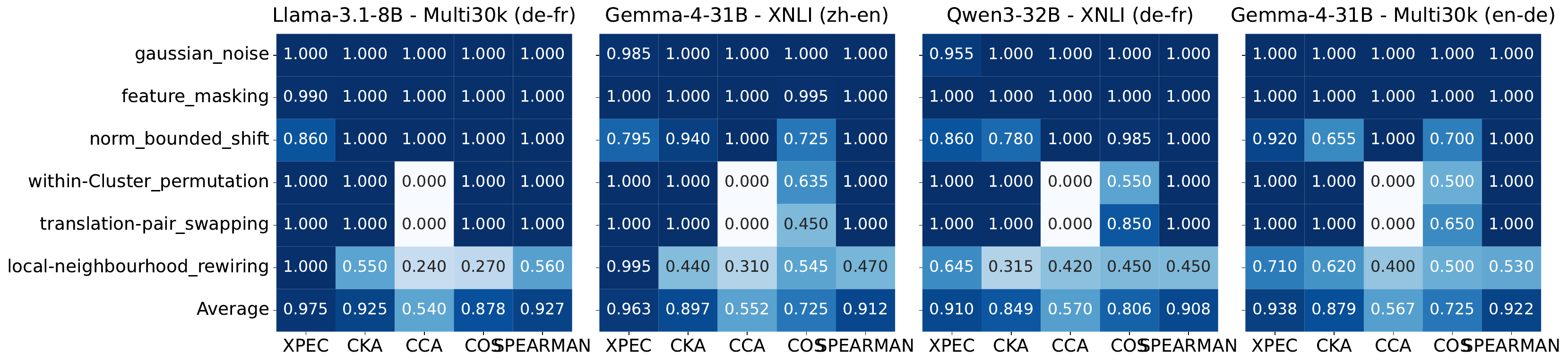}
    \caption{Mismatch detection AUROC across corruption types, models, and language pairs.}
    \label{fig:detection_plot}
\end{figure}

\Cref{fig:detection_plot} compares corruption-detection performance across settings. While global similarity and rank-based baselines such as CKA and Spearman detect isotropic perturbations, their performance drops to near-chance levels on \textit{Local-Neighborhood Rewiring}. Similarly, CCA fails under graph-based corruptions due to its invariance to linear transformations. In contrast, X-PEC maintains strong separability across all structural corruptions and remains sensitive to \textit{Local-Neighborhood Rewiring}, indicating that combining spectral analysis with local neighborhood geometry captures both global shifts and fine-grained topological degradation.

\begin{figure}[t]
    \centering
    
    \begin{subfigure}{\linewidth}
        \centering
        \includegraphics[width=1\linewidth]{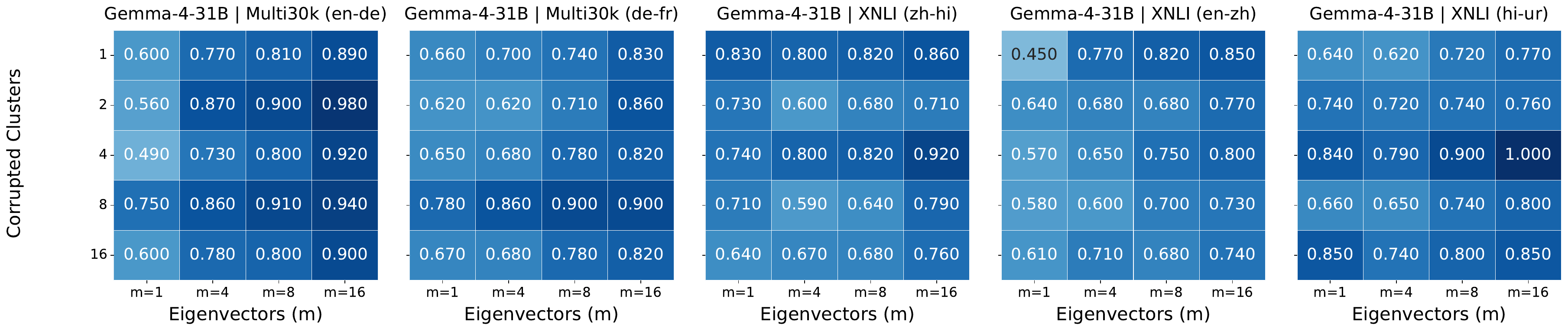}
        \label{fig:distributed-mismatch-auroc-gemma}
    \end{subfigure}
    
    \vspace{0 pt}
    
    \begin{subfigure}{\linewidth}
        \centering
        \includegraphics[width=1\linewidth]{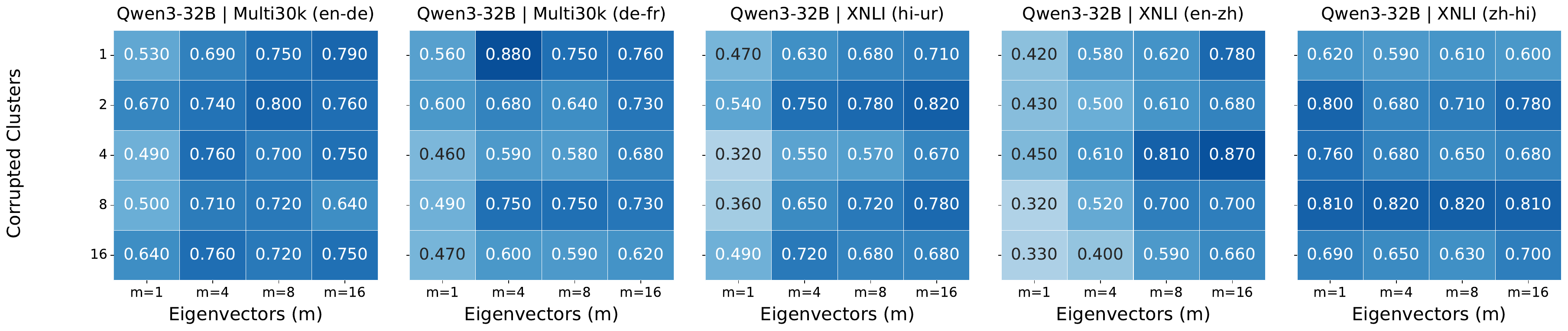}
        \label{fig:distributed-mismatch-auroc-qwen}
    \end{subfigure}

    \caption{AUROC scores for Gemma (top) and Qwen (bottom) across different settings.
            }
    \label{fig:distributed-mismatch}
\end{figure}

\Cref{fig:distributed-mismatch} addresses RQ2, showing that aggregating multiple spectral directions ($m > 1$) consistently outperforms the single-eigenvector baseline ($m=1$). When the corruption budget $B$ is distributed across clusters, spectral energy spreads across several eigendirections rather than concentrating in the leading eigenvector; increasing the spectral rank $m$ captures these diffuse shifts and improves AUROC.

\begin{table}
\centering
\caption{Precision (P@k) and Recall (R@k) obtained from \textsc{Qwen3-32B}.
        }
\label{tab:precision-recall}
\footnotesize
\resizebox{0.9\textwidth}{!}{%
\begin{tabular}{@{}lccccccc@{}}
\toprule
\multicolumn{2}{c}{\textbf{Dataset}} & \textbf{P@20} & \textbf{P@40} & \textbf{P@60} & \textbf{P@80} & \textbf{P@100}                               & \textbf{AP}         \\ \midrule
Multi30k          & (en–de)          & $1.000^{\pm 0.00}$  & $0.933^{\pm 0.06}$  & $0.808^{\pm 0.08}$  & $0.709^{\pm 0.08}$  & $0.617^{\pm 0.06}$   & $0.690^{\pm 0.06}$  \\
Multi30k          & (de–fr)          & $1.000^{\pm 0.00}$  & $0.950^{\pm 0.04}$  & $0.888^{\pm 0.04}$  & $0.792^{\pm 0.06}$  & $0.703^{\pm 0.06}$   & $0.793^{\pm 0.04}$  \\
XNLI              & (hi–ur)          & $0.995^{\pm 0.02}$  & $0.950^{\pm 0.04}$  & $0.870^{\pm 0.06}$  & $0.786^{\pm 0.04}$  & $0.704^{\pm 0.05}$   & $0.780^{\pm 0.05}$  \\
XNLI              & (en–zh)          & $0.980^{\pm 0.02}$  & $0.910^{\pm 0.04}$  & $0.768^{\pm 0.04}$  & $0.642^{\pm 0.03}$  & $0.561^{\pm 0.03}$   & $0.638^{\pm 0.03}$  \\
XNLI              & (zh–hi)          & $0.985^{\pm 0.02}$  & $0.957^{\pm 0.03}$  & $0.863^{\pm 0.04}$  & $0.773^{\pm 0.02}$  & $0.676^{\pm 0.03}$   & $0.754^{\pm 0.03}$  \\ \midrule
\multicolumn{2}{c}{}                 & \textbf{R@20} & \textbf{R@40} & \textbf{R@60} & \textbf{R@80} & \textbf{R@100}                               &                     \\ \midrule
Multi30k          & (en–de)          & $0.200^{\pm 0.00}$ & $0.373^{\pm 0.03}$ & $0.485^{\pm 0.05}$ & $0.567^{\pm 0.06}$ & $0.617^{\pm 0.07}$       &                     \\
Multi30k          & (de–fr)          & $0.200^{\pm 0.00}$ & $0.380^{\pm 0.02}$ & $0.533^{\pm 0.02}$ & $0.634^{\pm 0.05}$ & $0.703^{\pm 0.06}$       &                     \\
XNLI              & (hi–ur)          & $0.199^{\pm 0.00}$ & $0.380^{\pm 0.01}$ & $0.522^{\pm 0.03}$ & $0.629^{\pm 0.04}$ & $0.704^{\pm 0.05}$       &                     \\
XNLI              & (en–zh)          & $0.196^{\pm 0.01}$ & $0.364^{\pm 0.02}$ & $0.461^{\pm 0.02}$ & $0.514^{\pm 0.03}$ & $0.561^{\pm 0.03}$       &                     \\
XNLI              & (zh–hi)          & $0.197^{\pm 0.01}$ & $0.383^{\pm 0.01}$ & $0.518^{\pm 0.02}$ & $0.618^{\pm 0.02}$ & $0.676^{\pm 0.03}$       &                     \\ \bottomrule
\end{tabular}%
}
\end{table}

X-PEC attributions isolate corrupted instances among top-ranked candidates across all language pairs (\Cref{tab:precision-recall}). We corrupted $100$ random samples out of $1000$, where a random baseline yields $\text{AP} \approx 0.100$. X-PEC achieves $6$--$8\times$ this baseline across pairs. As $k$ increases, precision gradually declines while recall steadily improves. Performance is strongest on closely related pairs (Multi30k de--fr and XNLI hi--ur), whereas typologically distant cross-script pairs such as XNLI en--zh are more challenging.
\Cref{fig:qualitative-example} illustrates a localized mismatch detected by X-PEC. In the clean German space, the organizational-governance pair sits inside a tight neighborhood of administrative texts ($\text{sim}=0.984$). In the corrupted French space, Gaussian noise pushes the vector away from the manifold, reducing its top-3 neighbor similarities to $\approx 0.17$.

\begin{table*}[ht]
\centering
\caption{Alignment performance across XNLI cross-lingual setting (ID/OOD).}
\label{tab:alignment-merged}
\footnotesize
\resizebox{\textwidth}{!}{%
\begin{tabular}{@{}lccccc|ccccc@{}}
\toprule
\multirow{2}{*}[-0.5ex]{\textbf{Method}} & \multicolumn{5}{c}{\textbf{ID:} fr $\rightarrow$ de} & \multicolumn{5}{c}{\textbf{OOD:} en $\rightarrow$ fr} \\ 
\cmidrule(lr){2-6} \cmidrule(l){7-11} 
 & \textbf{CCA} & \textbf{Pearson} & \textbf{Spearman} & \textbf{Hit@5} & \textbf{Hit@10} & \textbf{CCA} & \textbf{Pearson} & \textbf{Spearman} & \textbf{Hit@5} & \textbf{Hit@10} \\ \midrule
None           & 0.028             & 0.004             & 0.004             & 0.000             & 0.001             & 0.035             & -0.010            & 0.000             & 0.000             & 0.001 \\
Cosine         & 0.058             & 0.804             & 0.777             & 0.437             & 0.514             & 0.032             & 0.001             & 0.003             & 0.000             & 0.002 \\
CKA            & 0.090             & \textbf{0.954}    & \textbf{0.940}    & 0.289             & 0.387             & 0.123             & 0.002             & 0.001             & 0.000             & 0.001 \\
\rowcolor{gray!30}
X-PEC          & \textbf{0.112}    & 0.812             & 0.830             & 0.281             & 0.370             & \textbf{0.211}    & \underline{0.004} & \underline{0.004} & 0.000             & 0.001 \\
\rowcolor{gray!30}
Cosine + X-PEC & \underline{0.105} & \underline{0.818} & 0.831             & \underline{0.583} & \underline{0.679} & \underline{0.186} & \textbf{0.007}    & \textbf{0.006}    & 0.000             & 0.001 \\
\rowcolor{gray!30}
CKA + X-PEC    & 0.082             & 0.923             & \underline{0.913} & \textbf{0.624}    & \textbf{0.738}    & 0.097             & 0.001             & 0.002             & 0.000             & 0.000 \\ \bottomrule
\end{tabular}%
}
\end{table*}

\Cref{tab:alignment-merged} addresses RQ4 on XNLI. In the in-domain setting, standard objectives face a trade-off: CKA maximizes global correlation (Pearson and Spearman) at the expense of retrieval, whereas Cosine improves retrieval with lower global alignment. Adding X-PEC resolves this trade-off: CKA + X-PEC more than doubles Hit@5 ($0.289 \rightarrow 0.624$) and nearly doubles Hit@10 ($0.387 \rightarrow 0.738$) while preserving high global correlation ($\text{Pearson}=0.923$), and Cosine + X-PEC similarly improves both retrieval and CCA.
In the out-of-distribution setting, standalone X-PEC and Cosine + X-PEC achieve the highest linear subspace alignment (CCA). However, zero-shot OOD retrieval remains near zero across all methods, indicating that while spectral regularization improves cross-lingual subspace structure, fine-grained instance retrieval on unseen language pairs still requires target-language anchor supervision.

\begin{figure*}[t]
\begin{tcolorbox}[colframe=black, colback=white, sharp corners, boxrule=0.5pt, fontupper=\footnotesize]

\boxheading{Example 1 \textbar\ X-PEC Contribution Score: 0.0175}
\textbf{Source (de):} Diese langfristigen Führer haben uns gesagt, dass sie, um die Kontinuität zu gewährleisten und die Abhängigkeit von einer einzelnen Person zu verringern, versuchten, ihre Rollen zu institutionalisieren [\dots] Diese langfristigen Führer haben nie gesagt, dass sie die Kontinuität gewährleisten wollen.\\
\textit{(EN: ``These long-term leaders told us that to ensure continuity and reduce reliance on a single person, they tried to institutionalize their roles [\dots] They never said they wanted to ensure continuity.'')}

\smallskip
\textbf{Reference (fr):} Ces dirigeants à long terme nous ont dit que pour aider à assurer la continuité et réduire la dépendance à l'égard d'un seul individu, ils ont tenté d'institutionnaliser leur rôle [\dots] Ces dirigeants à long terme n'ont jamais dit qu'ils voulaient assurer la continuité.

\boxheading{Neighbors in Space 1 (Clean German)}
\textbf{[sim=0.984]} Es wurde eine Herausforderung, die Arbeit verschiedener Beobachter zu integrieren, wenn sie ihre Aufmerksamkeit auf verschiedene Themen von Ort zu Ort konzentrierten [\dots] \textit{(EN: Challenging to integrate the work of different observers across topics.)}

\smallskip
\textbf{[sim=0.984]} Obwohl es in der Verantwortung des CIO liegt, die spezifischen Verantwortlichkeiten seiner Position auszuführen [\dots] ist der erfolgreiche CIO auf vertikale und horizontale Beziehungen innerhalb des Unternehmens angewiesen [\dots] \textit{(EN: Successful CIOs rely on vertical and horizontal organizational relationships.)}

\smallskip
\textbf{[sim=0.984]} Die Vorschriften des OPM erkennen an, dass leitende Führungskräfte in öffentlichen Organisationen die schwierige Aufgabe haben, die Bedürfnisse mehrerer Kunden auszugleichen [\dots] \textit{(EN: OPM regulations note that public-sector executives must balance competing stakeholder expectations.)}

\boxheading{Neighbors in Space 2 (Corrupted French)}
\textbf{[sim=0.171]} Ainsi, les organisations couronnées de succès reconnaissent et appliquent les efforts de réforme sur la base du lien essentiel entre la bonne gestion et les résultats [\dots] \textit{(EN: Successful organizations apply reform efforts linking good management to outcomes.)}

\smallskip
\textbf{[sim=0.171]} Les preuves favorisent une proposition bien plus simple. Une proposition beaucoup plus simple est favorisée par les preuves. \textit{(EN: The evidence favors a much simpler proposition.)}

\smallskip
\textbf{[sim=0.169]} Les interventions effectuées par les médecins dans un procès ont eu des résultats aussi bons que les interventions effectuées par des travailleurs sociaux et des psychologues [\dots] \textit{(EN: Interventions by doctors performed as well as those by social workers and psychologists.)}

\end{tcolorbox}
\caption{X-PEC diagnosing a localized mismatch in XNLI (de-fr). In the clean German space, the instance clusters tightly ($\text{sim}=0.984$) with organizational-governance texts. In the corrupted French space, Gaussian noise pushes the vector off the manifold ($\text{sim}\approx 0.17$), scrambling its $q$-NN neighborhood into unrelated topics.}
\label{fig:qualitative-example}
\end{figure*}

\section{Conclusion}
\label{sec:conclusion}

We presented \textbf{X-PEC}, a graph-spectral framework unifying mismatch detection, instance localization, and structural alignment via a multi-directional Ky-Fan discrepancy ($\Phi_m(\Delta L)$) over normalized $q$-NN Laplacians. Supported by guarantees of permutation invariance, perturbation stability, and sensitivity to distributed mismatch, X-PEC reliably detects and localizes corruptions across Multi30K and XNLI while substantially improving neighborhood-level retrieval under matched training budgets.

\bibliographystyle{splncs04}
\bibliography{references}
%




\end{document}